\documentclass{article}
\usepackage{spconf,amsmath,graphicx}
\usepackage{amsmath}
\usepackage{graphicx}
\usepackage{booktabs}
\usepackage[hidelinks]{hyperref}

\title{Grounding and Source Dependence: Complementary Alignment Scoring for S2ST Data Filtering}

\name{Qixu Chen$^1$, Satoshi Nakamura$^2$}

\address{
$^1$ School of Data Science\\
$^2$ School of Artificial Intelligence \\
The Chinese University of Hong Kong, Shenzhen, China
}

\begin{document}
\maketitle

\begin{abstract}
Large-scale mined parallel speech corpora are crucial for end-to-end
speech-to-speech translation (S2ST), but frequently contain global
mismatches and local omissions that degrade S2ST performance but are not
captured by a single utterance-level quality score. We decompose paired-speech
alignment into two
complementary likelihood-based criteria over discrete target units. The
\emph{grounding score} (GS) measures the likelihood gain from source conditioning
over a target-only unit language model, while the \emph{source dependence score}
(SDS) aggregates the lower-tail likelihood change caused by masking local
source windows. Separately adapted speech-to-unit models produce continuous,
interpretable scores that are standardized and combined for data ranking. Experiments on CVSS-C and SpeechMatrix show improvements over
unfiltered training, yielding gains of 1.19 ASR-BLEU on FR--EN and 2.19
ASR-BLEU on DE--EN.
\end{abstract}


\section{Introduction}
\label{sec:intro}

% End-to-end speech-to-speech translation (S2ST) directly maps source speech to target-language speech, avoiding intermediate text representations and reducing error propagation in cascaded ASR--MT pipelines \cite{weiss2017,jia2019direct}. Despite recent progress, S2ST remains strongly constrained by the quality of available training data. In practice, large-scale paired speech corpora, such as SpeechMatrix \cite{chen2022speechmatrix}, are often mined or automatically aligned and therefore contain substantial noise, segmentation errors, and inconsistent translation fidelity. These issues weaken supervision and motivate effective data filtering for S2ST training. 

% Data filtering has been widely studied in machine translation, including trusted-data denoising, curriculum-based selection, and embedding-based mining \cite{wang2018denoising,zhang2019curriculum,chaudhary2019low, guo2018effective}. In contrast, S2ST filtering has received limited attention. Existing methods rely on duration/ASR ratios \cite{srivastava2024case} or sentence-level QE scores \cite{dale-costa-jussa-2024-blaser}, both of which are insensitive to local alignment failures.
End-to-end speech-to-speech translation (S2ST) directly maps source speech
to target-language speech, avoiding intermediate text and error propagation
through cascaded ASR--MT systems \cite{jia2019direct}. Its
performance, however, depends critically on training-data quality.
Large-scale mined corpora such as SpeechMatrix often contain acoustic noise,
boundary errors, and inconsistent translation fidelity
\cite{chen2022speechmatrix}, motivating effective data filtering.

Filtering has been extensively studied in machine translation through
trusted-data denoising and embedding-based selection
\cite{wang2018denoising,chaudhary2019low},
but remains underexplored for S2ST. Existing approaches
use duration/ASR ratios \cite{srivastava2024case} or sentence-level QE scores
\cite{dale-costa-jussa-2024-blaser}, both of which are insensitive to local alignment failures. Our previous work trained an audio-language model on ranker-generated
pseudo-labels to make binary keep/drop decisions
\cite{chen2026audiollm}. While effective, this
approach relies on a large audio-language model, which is
computationally heavy and provides black-box scores with limited diagnostic insight.

% To address S2ST data filtering directly, our previous work introduced an audio-language model that predicts binary keep/drop decisions for paired speech using pseudo-labels generated by a lightweight ranker \cite{chen2026audiollm}. While effective, this approach relies on a large audio-language model, which is computationally heavy and provides black-box scores without explicit diagnostic insight. Our previous work trained an audio-language model on ranker-generated
% pseudo-labels to make binary keep/drop decisions
% \cite{chen2026audiollm}. While effective, this
% approach relies on a large audio-language model, which is
% computationally heavy and provides black-box scores with-
% out explicit diagnostic insight.

To address these limitations, we develop two lightweight,  interpretable
likelihood-based scorers, enabled by recent advances in speech discretization.
Self-supervised models have made discrete units a practical representation of
speech \cite{hsu2021hubert,lakhotia2021gslm}, while S2UT casts target-speech
generation as autoregressive prediction of these units \cite{lee2021s2ut}.
This provides a common probability space for comparing source-conditioned and
target-only likelihoods, connecting speech-language-model scoring
\cite{maiti2023speechlmscore} with conditional-information objectives
\cite{zhang-etal-2022-conditional}.

\begin{figure}[t]
  \centering
  \includegraphics[width=\columnwidth]{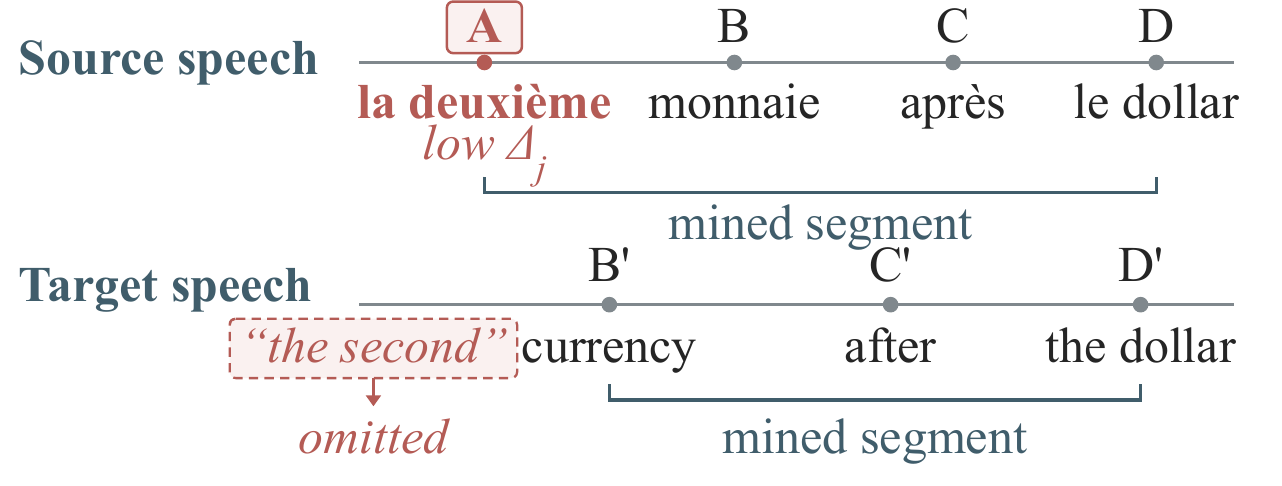}
  \caption{A local coverage failure in SpeechMatrix. Matching letters (e.g.,
  \(B\) and \(B'\)) indicate semantically aligned source--target regions.
  While the pair is globally well aligned, source span \(A\)
  (``\emph{deuxi\`eme}'') is missing from the target, yielding a low
  \(\Delta_j\).}
  \label{fig:sds_omission_case}
\end{figure}

This formulation lets us assess alignment through two complementary tests:
(1) whether the source improves target prediction beyond what a target-only
model can predict, and (2) whether each local source region supports the
observed target. We capture the former with a \emph{grounding score} (GS), defined
as the likelihood gain from source conditioning, and the latter with a
\emph{source dependence score} (SDS), defined as the likelihood change under
local source masking. Neither signal alone is sufficient: grounding can miss
local omissions, whereas source dependence alone does not establish global
translation adequacy. As shown in Figure~\ref{fig:sds_omission_case}, a pair
that ranks in the top 9\% by GS falls in the
bottom 2.2\% by SDS, consistent with the omission of the source
word ``\emph{deuxi\`eme}'' from the translation. Together, the two scores
provide complementary, continuous, and interpretable criteria for ranking
mined S2ST pairs.

The contributions of this paper are:
(1) We decompose paired-speech alignment into global grounding and local source
dependence, and introduce lightweight, continuous likelihood-based scores for
both.
(2) We show that the two scores capture complementary alignment failure modes
and that their combination improves mined-data filtering and downstream S2ST
performance.

\section{Method}
\label{sec:method}

Given a source--target speech pair, we tokenize the target speech and compute
two likelihood-based scores using separately trained S2UT models. The
standardized scores are subsequently combined to rank mined pairs for
filtering.

\subsection{Alignment Scoring Framework}
\label{sec:alignment_scores}

Let \(X\) and \(Y\) denote the source and target speech waveforms. A speech
tokenizer maps \(Y\) to a discrete unit sequence
\(U=\operatorname{Tok}(Y)=(u_1,\ldots,u_N)\). For a source-conditioned S2UT
model \(\theta\), we define the length-normalized log likelihood of the observed
target as
\begin{equation}
\ell_{\theta}(X,U)=\frac{1}{N}\sum_{t=1}^{N}
\log p_{\theta}(u_t\mid u_{<t},X).
\label{eq:conditional_likelihood}
\end{equation}
We denote the parameters of the separately trained GS and
SDS scorers by \(\theta_G\) and \(\theta_D\) respectively.

\subsubsection{Grounding score}

Following the conditional-information perspective underlying CBMI
\cite{zhang-etal-2022-conditional}, which measures source contribution by
contrasting source-conditioned and target-only probabilities, we use a fixed
target-only unit language model \(\phi\) to discount likelihood that does not
require the source:
\begin{align}
\ell_{\mathrm{LM}}(U)
 &=\frac{1}{N}\sum_{t=1}^{N}\log p_{\phi}(u_t\mid u_{<t}),\\
G(X,Y)&=\ell_{\theta_G}(X,U)-\ell_{\mathrm{LM}}(U).
\label{eq:grounding_score}
\end{align}
Thus, \(G\) is the length-normalized log-likelihood gain obtained from
observing \(X\): it is high when the source increases the probability of the
observed target units. Figure~\ref{fig:alignment_scores}(a) illustrates the
computation.

\subsubsection{Source dependence score}

\begin{figure*}[t]
  \centering
  \includegraphics[width=0.46\textwidth]{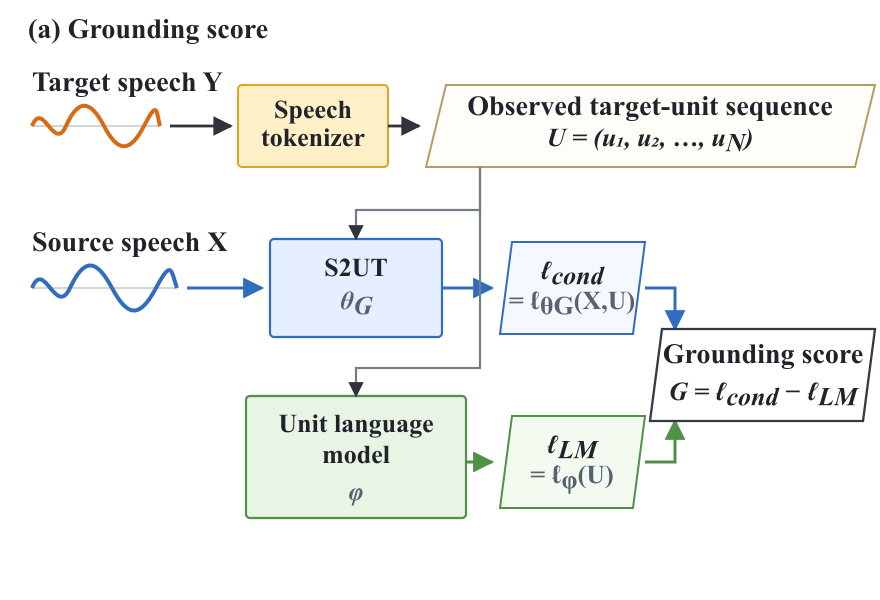}\hfill
  \includegraphics[width=0.46\textwidth]{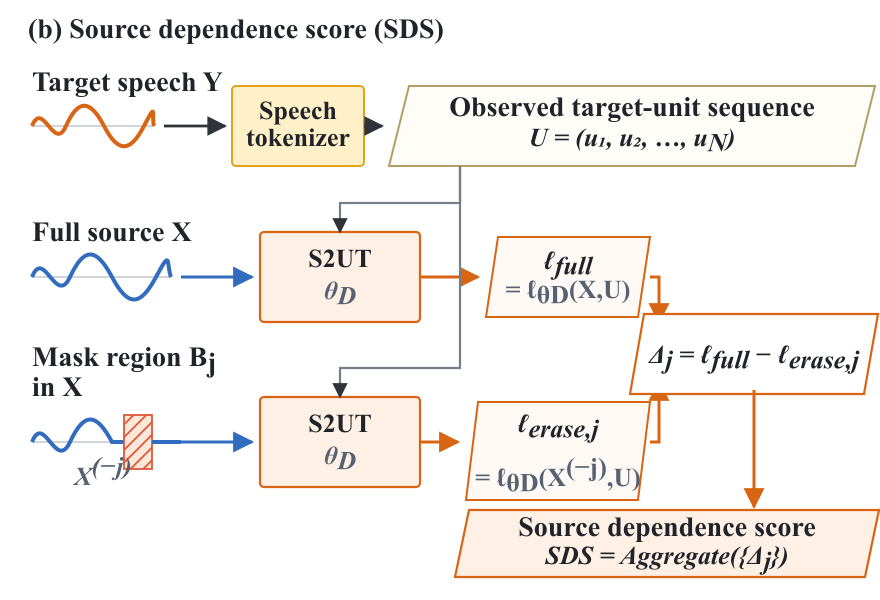}
  \caption{Complementary alignment scores. (a) GS contrasts
  source-conditioned and target-only likelihoods. (b) SDS aggregates the
  target-likelihood changes caused by local source masking.}
  \label{fig:alignment_scores}
\end{figure*}

Grounding is computed at the utterance level and may overlook localized
omissions. Following leave-one-out attribution, which measures a region's
importance by the likelihood change caused by its removal
\cite{liu2025attribot}, SDS tests whether each local source window contributes
to predicting the observed target. Let \(\mathcal{J}\) index local windows on the subsampled encoder time axis,
and let \(X^{(-j)}\) denote the input with the corresponding pre-subsampling
filter-bank frames replaced by their utterance-level per-feature mean. To prevent
well-supported windows from obscuring localized failures, we aggregate the
lower tail of the local effects:
\begin{equation}
\begin{aligned}
\Delta_j(X,Y)
&=\ell_{\theta_D}(X,U)-\ell_{\theta_D}(X^{(-j)},U),\\
D(X,Y)
&=\operatorname{BMean}_{k\%}
  \!\left(\{\Delta_j(X,Y)\}_{j\in\mathcal{J}}\right).
\end{aligned}
\label{eq:sds_score}
\end{equation}
Here, \(\operatorname{BMean}_{k\%}\) averages the lowest \(k\%\) of the local
effects, so \(D\) measures the average dependence of the least-supported source
windows. Positive \(\Delta_j\) indicates source support, values near zero
indicate weak dependence, and negative values mean that masking makes the
target more likely. Thus, a window covering the omitted span \(A\) in
Figure~\ref{fig:sds_omission_case} can yield a low \(\Delta_j\) and lower the
SDS. Figure~\ref{fig:alignment_scores}(b) summarizes the procedure.

For data ranking, we combine the standardized scores as
\(Q_{\lambda}(X,Y)=z(G(X,Y))+\lambda z(D(X,Y))\), where \(\lambda\geq 0\) controls the contribution of local source dependence and \(z(\cdot)\) denotes z-normalization over the entire scored candidate pool.

\subsection{Model Training}
\label{sec:training}

The pretrained S2UT model is optimized for translation rather than
alignment-quality ranking. We therefore train \(\theta_G\) and \(\theta_D\)
separately using score-specific preference pairs.

\noindent\textbf{Grounding.}
Following our previous work \cite{chen2026audiollm}, we select high-confidence
positive pairs using acoustic, perceptual, and semantic criteria. We construct
negative targets in two ways: unit-level shuffling corrupts the original target
sequence, while utterance-level target swapping replaces the complete target
with a length-matched target from another pair. Within each source group, we
impose \(\text{positive}\succ\text{shuffle}\) and
\(\text{positive}\succ\text{target-swap}\), defining the preference set
\(\mathcal{P}_G\). Using pairwise learning-to-rank
\cite{burges2010ranknet2lambdamart}, we minimize
\begin{equation}
\mathcal{L}_{G}=\frac{1}{|\mathcal{P}_G|}
\sum_{(a,b)\in\mathcal{P}_G}
\operatorname{softplus}\!\left(G_b-G_a\right)
+\beta_G\|\theta_G-\theta_0\|_2^2.
\label{eq:grounding_loss}
\end{equation}
Here, \(\theta_G\) denotes the trainable parameters and \(\theta_0\) their
initial values. The UnitLM remains fixed, so the target-only reference in
\(G\) is unchanged during training.

\noindent\textbf{Source dependence.}
We reuse the high-confidence pairs from grounding training as complete
positives. Using ASR transcripts, we employ a text LLM to
identify otherwise aligned
pairs containing a substantial source span with no semantic counterpart in
the target; only these local-omission cases are retained as negatives.
Complete and omission pairs are matched by source duration and
target-to-source duration ratio to reduce length-related shortcuts. For each
complete--omission preference \(a\succ b\), we minimize
\begin{equation}
\begin{aligned}
\mathcal{L}_{D}
&=\frac{1}{|\mathcal{P}_D|}
\sum_{(a,b)\in\mathcal{P}_D}
\operatorname{softplus}\!\left(\frac{D_b-D_a}{\tau_D}\right)\\
&\quad+\alpha_D\mathcal{L}_{\mathrm{CE}}^{+}
+\beta_D\|\theta_D-\theta_0\|_2^2,
\end{aligned}
\label{eq:sds_rank_loss}
\end{equation}
where \(\tau_D\) is a fixed temperature used to rescale the relatively small numerical differences in SDS and
\(\mathcal{L}_{\mathrm{CE}}^{+}\) is the target-unit cross-entropy on positive
pairs. The LLM and transcripts are used only to construct training
preferences; SDS inference operates directly on speech.

\section{Experiments}
\label{sec:experiments}

\subsection{Experimental Setup}
Following our previous work \cite{chen2026audiollm}, we conduct the main
experiments on FR--EN and additionally evaluate DE--EN to examine
generalization to another language direction. The FR--EN candidate data
comprise all CVSS-C training pairs \cite{jia2022cvss} and a fixed 20\% subset of
SpeechMatrix \cite{chen2022speechmatrix}. CVSS-C is always retained, while
filtering is applied only to SpeechMatrix.

All S2ST systems use the Transformer S2UT architecture \cite{lee2021s2ut}
without auxiliary CTC or auto-encoding objectives. Unless otherwise stated,
training follows the Fairseq S2UT recipe.\footnote{\url{https://github.com/facebookresearch/fairseq/blob/main/examples/speech_to_speech/docs/direct_s2st_discrete_units.md}}
Each system is trained from scratch using four A100 GPUs, FP16, at most 300k
updates, with early stopping using a patience of 5. Generated speech is transcribed
by a fixed wav2vec~2.0 ASR model \cite{baevski2020wav2vec2}, and we report
ASR-BLEU computed with SacreBLEU \cite{post2018call} on the corresponding
official CVSS-C test set.

\subsection{Baselines}
We compare against (i) unfiltered and random selection; (ii) text-mediated
semantic filtering using BLEURT \cite{sellam-etal-2020-bleurt} and an LLM adequacy judge; (iii) speech-based
BLASER~2.0-QE \cite{dale-costa-jussa-2024-blaser}; and (iv) the multi-signal
ranker and binary audio-LLM filter from our previous work
\cite{chen2026audiollm}.

\subsection{Implementation Details}
We adopt the S2UT architecture \cite{lee2021s2ut} for both scorers, with two
stride-2 convolutional subsampling layers, a 12-layer encoder, a six-layer
decoder, and model dimension 256. Both scorers are pretrained on CVSS-C with the Fairseq recipe (up to 300k updates, patience 5), then optimized separately. The grounding scorer
additionally uses a target-only UnitLM \(\phi\), a six-layer Transformer with
model dimension 256, FFN dimension 1024, and four attention heads. It is
trained on CVSS-C target-unit sequences for at most 100k updates and then
frozen.

\noindent\textbf{Grounding.}
We use 16,250 high-confidence positive pairs selected as in our previous
work. For each positive, we construct four negatives: light, medium, heavy,
and target-swap, yielding 65,000 negatives and 65,000 preference pairs.
We divide a target sequence of \(N\) units into
\(M=\lceil N/8\rceil\) non-overlapping chunks of eight units, with a
possibly shorter final chunk. Light corruption randomly selects
\(\lceil0.15M\rceil\) chunks and shuffles the units within each selected
chunk. Medium corruption selects a contiguous span of
\(\lceil0.40M\rceil\) chunks and permutes their order. Heavy corruption
permutes all \(M\) chunks. For medium and heavy corruption, the units within
each selected chunk are additionally shuffled with probability 0.5.
Finally, target-swap replaces the target with another utterance's target,
with a target-unit length ratio in \([0.8,1.25]\) relative to the original.

We train \(\theta_G\)
for five epochs using AdamW with a learning rate of \(2\times10^{-5}\). We
update the decoder cross-attention and the last two decoder FFN blocks, with
\(\beta_G=10^{-4}\).

\noindent\textbf{Source dependence.}
We use 15,000 complete positives and 5,000 local-omission negatives. The
negative pool is cycled to form approximately 15,000 preference pairs. For SDS, we use 19-step windows with a stride of 10 on the subsampled
encoder time axis and set \(k=20\). We set \(\tau_D=0.01\), \(\alpha_D=0.02\), and
\(\beta_D=10^{-4}\), and train \(\theta_D\) for three epochs using AdamW
with a learning rate of \(2\times10^{-6}\). The SDS model updates the same
decoder modules as GS model, together with the final encoder layer and its
normalization.

% Scorer-training data are split at the source speech into training,
% development, and test sets in an 8:1:1 ratio, and we evaluate
% \(Q_{\lambda}(X,Y)\) with \(\lambda\in\{0,0.3,0.5,1.0\}\).

Scorer data are split 8:1:1 into training, development,
and test sets. To select \(\lambda\), we construct a separate development
set from the top- and bottom-ranked groups produced by our previous ranker
\cite{chen2026audiollm}. After removing all pairs used to adapt either
scorer, we retain 10{,}000 pairs from each group and maximize ROC-AUC over
\(\lambda\in\{0,0.05,\ldots,1.0\}\). This selects \(\lambda=0.15\) for
FR--EN and \(0.75\) for DE--EN. For comparison, we also report
\(Q_{\lambda}\) for \(\lambda\in\{0,0.3,0.5,1.0\}\).

\section{Results}
\label{sec:results}

\subsection{Main Results}
\label{sec:main_results}

Table~\ref{tab:main_results} compares filtering strategies on CVSS-C +
SpeechMatrix. For a matched-budget comparison with our previous audio-LLM,
each filtered system retains 270{,}408 SpeechMatrix pairs, giving 477{,}773
training pairs after adding CVSS-C. GS + SDS achieves the best result of
22.51 ASR-BLEU at \(\lambda=0.3\) (row~11), improving over Unfiltered and
GS by 1.19 and 0.28 points, respectively. It outperforms all other
matched-budget baselines and remains 0.21 points below the previous binary
audio-LLM, while avoiding large-model inference and producing continuous,
interpretable scores.

The AUC-preferred \(\lambda=0.15\) obtains 22.37 (row~10), only 0.14
points below the best tested weight without using downstream BLEU for
selection. Performance remains similar at \(\lambda=0.5\), but decreases
to 21.88 at \(\lambda=1.0\), indicating that SDS complements GS when
moderately weighted.

\begin{table}[t]
  \centering
  \small
  \setlength{\tabcolsep}{2pt}
  \begin{tabular}{@{}r lrc@{}}
    \toprule
    \textbf{\#} & \textbf{Filtering / Dataset}
      & \textbf{Retained} & \textbf{BLEU} \\
    \midrule
    1 & CVSS-C only (reproduced)
      & 207{,}365 & 15.93 \\
    2 & Unfiltered CVSS-C + SM
      & 614{,}265 & 21.32 \\
    \midrule
    3 & Random selection
      & 477{,}773 & 21.27 \\
    4 & BLEURT filtering
      & 477{,}773 & 22.09 \\
    5 & BLASER~2.0-QE
      & 477{,}773 & 21.71 \\
    6 & LLM adequacy judge (70B)
      & 477{,}773 & 22.32 \\
    7 & Multi-signal ranker
      & 477{,}773 & 21.91 \\
    8 & Previous binary audio-LLM
      & 477{,}773 & \underline{22.72} \\
    \midrule
    9 & GS
      & 477{,}773 & 22.23 \\
    10 & GS + SDS (\(\lambda=0.15\))\(^{\dagger}\)
      & 477{,}773 & 22.37 \\
    \textbf{11} & \textbf{GS + SDS (\(\lambda=0.3\))}
      & \textbf{477{,}773} & \textbf{22.51} \\
    12 & GS + SDS (\(\lambda=0.5\))
      & 477{,}773 & 22.48 \\
    13 & GS + SDS (\(\lambda=1.0\))
      & 477{,}773 & 21.88 \\
    \bottomrule
  \end{tabular}
  \caption{Filtering comparison on CVSS-C + SpeechMatrix
  FR\(\rightarrow\)EN. Baseline results are taken from our previous work
  \cite{chen2026audiollm}. \(^{\dagger}\)AUC-preferred \(\lambda\);
  bold indicates our best downstream result.}
  \label{tab:main_results}
\end{table}

\subsection{Additional Analyses}
\label{sec:additional}

\noindent\textbf{Generalization to German--English.}
The DE--EN data comprise 127{,}822 CVSS-C and 482{,}446 SpeechMatrix
pairs. All filtered systems retain 453{,}197 training pairs. As shown in
Table~\ref{tab:de_results}, GS improves ASR-BLEU from 13.27 to 14.99,
while GS + SDS reaches 15.46 at \(\lambda=1.0\), improving over
Unfiltered and GS by 2.19 and 0.47 points, respectively. The AUC-preferred
\(\lambda=0.75\) obtains 15.37, only 0.09 points below the best tested
weight. Notably, both settings outperform the previous binary audio-LLM,
demonstrating the effectiveness of the complementary scores on DE--EN.

\begin{table}[t]
  \centering
  \small
  \setlength{\tabcolsep}{3pt}
  \begin{tabular}{@{}lrc@{}}
    \toprule
    \textbf{Filtering method}
      & \textbf{Retained} & \textbf{BLEU} \\
    \midrule
    Unfiltered
      & 610{,}268 & 13.27 \\
    Random selection
      & 453{,}197 & 12.64 \\
    GS
      & 453{,}197 & 14.99 \\
    GS + SDS (\(\lambda=0.3\))
      & 453{,}197 & 14.11 \\
    GS + SDS (\(\lambda=0.5\))
      & 453{,}197 & 14.81 \\
    GS + SDS (\(\lambda=0.75\))\(^{\dagger}\)
      & 453{,}197 & 15.37 \\
    \textbf{GS + SDS (\(\lambda=1.0\))}
      & \textbf{453{,}197} & \textbf{15.46} \\
    Previous binary audio-LLM
      & 453{,}197 & 15.14 \\
    \bottomrule
  \end{tabular}
  \caption{Filtering comparison on CVSS-C + SpeechMatrix
  DE\(\rightarrow\)EN. \(^{\dagger}\)AUC-preferred \(\lambda\);
  bold indicates our best downstream result.}
  \label{tab:de_results}
\end{table}

\noindent\textbf{Reducing clean supervision.}
As an additional data-budget analysis, we subsample FR--EN CVSS-C to
127{,}822 pairs, matching DE--EN. Retaining 349{,}951 SpeechMatrix pairs,
GS + SDS with the preset \(\lambda=0.3\) reaches 21.12 ASR-BLEU, compared
with 20.18 for Unfiltered and 20.32 for random selection. At the
270{,}408-pair SpeechMatrix budget matched to our previous audio-LLM,
the preset \(\lambda=0.5\) obtains 20.83, compared with 20.97 for the
audio-LLM and 20.07 for random selection. Thus, the proposed scores remain
effective with less clean supervision and competitive with the audio-LLM
at a matched data budget.

\section{Conclusion}
\label{sec}

We introduce grounding and source dependence scores for S2ST data filtering. Their combination improves downstream translation while providing
continuous and interpretable quality estimates. As their optimal balance
varies across language directions, future work will explore joint training
and adaptive score fusion. 

\section{Acknowledgments}
This work was supported by the National Natural Science
Foundation of China under Project W2531054 and the Program for
Guangdong Introducing Innovative and Entrepreneurial Teams.
\bibliographystyle{IEEEbib}
\bibliography{mybib}

\end{document}